\documentclass{article}

\usepackage{microtype}
\usepackage{graphicx}
\usepackage{subcaption}
\usepackage{booktabs,multirow,graphicx}
\usepackage[table]{xcolor}

\usepackage{hyperref}

\usepackage[preprint]{icml2027}

\usepackage{etoolbox}
\patchcmd{\printAffiliationsAndNotice}
  {{\bf AUTHORERR: Missing \textbackslash{}icmlcorrespondingauthor.}}
  {}
  {}
  {\PackageError{FreeRoll}{Could not adapt the affiliation notice}{}}

\usepackage{amsmath}
\usepackage{amssymb}
\usepackage{mathtools}
\usepackage{amsthm}

\usepackage[capitalize,noabbrev]{cleveref}

\theoremstyle{plain}

\theoremstyle{definition}

\theoremstyle{remark}

\usepackage[textsize=tiny]{todonotes}

\newcommand{\ourmethod}{FreeRoll}
\newcommand{\Budget}{Adaptive Budget Allocator}
\usepackage{CJKutf8}

\icmltitlerunning{FreeRoll}

\begin{document}
\begin{CJK*}{UTF8}{gbsn}

\twocolumn[
  \icmltitle{FreeRoll: An Overlooked Free Lunch for Accelerating Flow Matching Reinforcement Learning}

  \icmlsetsymbol{equal}{*}
  \icmlsetsymbol{lead}{\ensuremath{\dagger}}

  \begin{icmlauthorlist}
    \icmlauthor{Renye Yan}{equal,pku}
    \icmlauthor{Jikang Cheng}{equal,lead,pku}
    \icmlauthor{Yi Gao}{equal,pku}
  \end{icmlauthorlist}

  \icmlaffiliation{pku}{Peking University, Beijing, China}
  \icmlkeywords{Generative Models, Reinforcement Learning, Flow Matching, Adaptive Rollouts}

  \vskip 0.3in
]

\printAffiliationsAndNotice{%
  \icmlEqualContribution.
  \textsuperscript{\ensuremath{\dagger}}Project lead.
}

\begin{abstract}

Prior work improves Reinforcement Learning (RL) efficiency for generative models mainly through training strategies. Less attention goes to rollout costs. Rollouts provide samples and rewards for policy updates across RL methods, yet most existing methods adopt a fixed number of sampling steps. Optimizing dynamic sampling budgets could offer a shared, adaptable component without changing existing methods learning objectives or policy update rules. Redesigning rollouts requires checking whether current paradigms conflate sample quality with learning signal quality. Rollouts should provide effective optimization signals, not high quality sampling images. Longer rollouts may improve sampling quality, but this is not RL's ultimate goal. 
So rollout compute should thus be allocated based on learning signal quality, not image quality. We propose \ourmethod, a Free Lunch approach that improves training efficiency through adaptive rollout optimization. We train \Budget~(ABA) using latents, prompts, and preceding denoising trends to allocate sampling budgets. Model performance under a standard inference protocol, in turn, provides feedback for optimizing ABA. This enables recursive joint evolution of generation capabilities and compute allocation. \ourmethod 
reduces average training costs by 49.2\% while improving average performance by 3.1\% without \textbf{\textit{any}} compromise.

\end{abstract}

\section{Introduction}
\begin{figure}[t]
    \centering
    \includegraphics[width=\columnwidth]{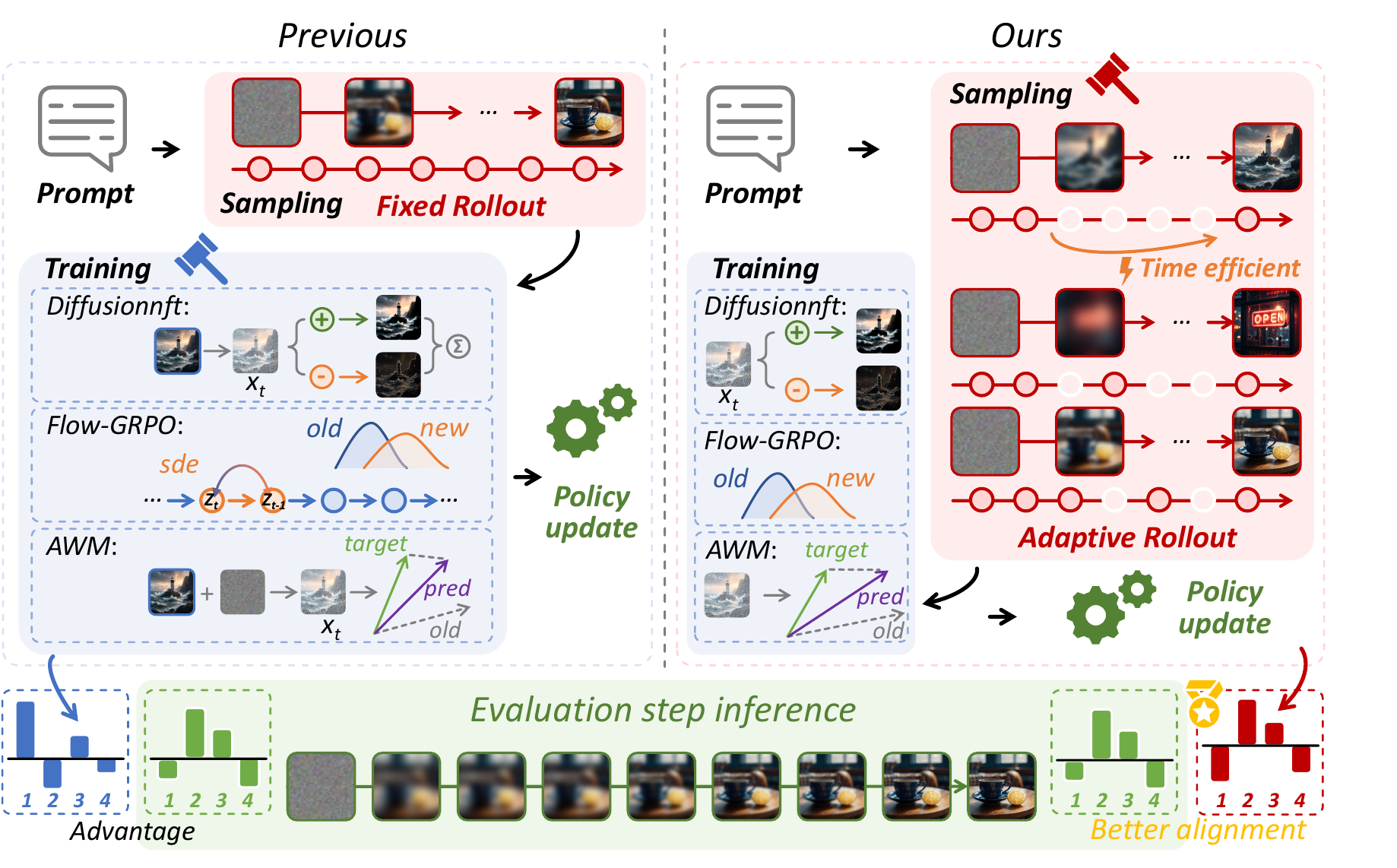}
    \caption{\textbf{Motivation and overview of our framework.}
    (\textbf{Left}) \textit{Previous} RL post-training methods for diffusion models (e.g., DiffusionNFT~\cite{zheng2026diffusionnft}, Flow-GRPO~\cite{liu2026flow}, and AWM~\cite{xue2026awm}) focus primarily on the training-side update while applying a uniform \textit{Fixed Rollout} schedule to all prompts. 
    (\textbf{Right}) \textit{Ours} shifts the focus to prompt-aware \textit{Adaptive Rollout} during sampling, dynamically allocating denoising steps according to prompt complexity while remaining \textit{\textbf{plug-and-play across all}} three RL frameworks. This design simultaneously achieves substantial \textit{Time efficiency} and \textit{Better alignment} between rollout and evaluation-step inference advantages.
    }
    \label{fig:motivation}
\end{figure}



Reinforcement Learning (RL) for generative models has made progress~\cite{black2024training,yan2025entropy,liu2026flow}. Most efficiency improvements focus on training strategies. Yet a Free Lunch may lie in an overlooked part of RL. A plug-and-play component could substantially reduce costs while preserving final performance. This opportunity lies in rollout~\cite{uehara2024understanding,lamba2025alignment,liu2026alignment}. This essential RL component generates images through iterative denoising and scores them, providing training samples for policy updates. RL methods differ in learning objectives and update rules, but all rely on rollout~\cite{fan2023dpok,liu2026flow,zheng2026diffusionnft,xue2026awm}. Optimizing costs in this shared component could thus offer a general acceleration scheme. However, realizing this potential requires rethinking how rollout computation should be allocated. Thus, we must revisit several key questions. \textit{Do fixed rollouts truly meet RL training needs? Do existing methods conflate high quality samples with high quality learning signals? Do more rollout denoising steps actually make RL more effective?}


Answering these questions requires distinguishing the goals of generative inference and RL rollouts. In inference, more denoising steps aim to improve final image quality. In RL training, rollouts instead aim to provide effective learning signals for policy optimization. Consider RL methods based on relative rewards~\cite{liu2026flow,shao2024deepseekmath}. Policy optimization depends not only on the absolute rewards of sampling image, but more importantly on their relative reward differences within each group. Thus, more denoising steps may improve sampling quality without improving relative reward relationships. Using sampling quality as the main measure of rollout compute value may not match RL's actual optimization needs. This goal mismatch reveals potential redundancy in rollouts. Some denoising steps improve sampling quality without necessarily offering corresponding learning gains. Therefore, Rollout compute should be valued by its contribution to model learning, not merely by sampling quality.


Furthermore, the rollout budget needed for effective learning signals is not constant. It depends jointly on prompt complexity, denoising trajectory evolution, and the model's current capabilities. Prompts vary greatly in generation difficulty and may require different sampling budgets for effective learning signals~\cite{yan2026less}. As the model evolves during RL training, compute needs also change for the same prompt and denoising state. Fixed rollouts cannot explicitly track these changes or adjust compute allocation in real time based on actual learning outcomes. This leaves rollout budgets without an effective link or feedback mechanism to RL optimization needs. Unlocking this Free Lunch thus requires more than naively reducing rollout steps. It requires dynamically allocating sampling compute for effective learning signals according to actual learning needs across trajectories and training stages.


Based on these insights, we propose \ourmethod. It focuses on how rollout budgets affect subsequent model learning, rather than primarily on sampling quality. We first follow the original denoising trajectory to obtain reliable latents. Then, we combine them with prompts and preceding denoising trends to train \Budget~(ABA), which adaptively predicts the remaining sampling budget. As model capabilities evolve during training, the compute allocation policy must adapt accordingly. For real time adaptation, we introduce bidirectional recursive joint evolution driven by performance feedback. ABA serves the model by dynamically allocating rollout compute. In turn, model performance changes under a standard inference protocol guide ABA optimization. 


Our three main contributions are as follows.
(1) An Overlooked Free Lunch. We reveal an underexplored optimization opportunity in RL for generative models. More rollout steps and better sample quality do not necessarily yield more effective learning signals. We reformulate rollout as dynamic compute allocation guided by learning outcomes. (2) A Plug and Play Rollout Framework. We propose \ourmethod, which decouples adaptive rollout compute allocation from RL optimization. It supports existing RL methods without changing learning objectives or policy update rules. (3) Performance Driven Recursive Joint Evolution. We introduce recursive joint evolution driven by performance feedback under standard inference. Bidirectional feedback and alternating optimization between the model and \Budget keep rollout compute allocation aligned with evolving model capabilities. This enables more efficient generative policy optimization.

\section{Method}

Sec.\ref{RL_GM} presents the basic mathematical definitions. Sec.\ref{adaroll} reformulates fixed step rollouts as dynamic compute allocation conditioned on generation states and details adaptive rollout implementation. Sec.~\ref{Co-Evolution} introduces recursive joint evolution driven by performance feedback. This enables the step prediction model to continually adapt compute allocation as the generative model's capabilities evolve.

\subsection{Reinforcement Learning in Generative Models}
\label{RL_GM}

\noindent\textbf{\textit{Flow-Matching Models.}}
Given a clean data sample $\mathbf{x}_0$ and Gaussian noise $\boldsymbol{\epsilon} \sim \mathcal{N}(\mathbf{0},\mathbf{I})$, their linear interpolation is given by:
\begin{equation}
    \mathbf{x}_t
    =
    (1-t)\mathbf{x}_0+t\boldsymbol{\epsilon}.
    \label{eq:flow_interpolation}
\end{equation}

Here, $t \in [0,1]$ is the continuous time variable, and $\mathbf{x}_t$ is the latent state at time $t$. The conditional generative model learns a velocity field through the following objective:
\begin{equation}
    \mathcal{L}_{\mathrm{FM}}(\boldsymbol{\theta})
    =
    \mathbb{E}
    \left[
        \left\|
        \mathbf{v}_{\boldsymbol{\theta}}
        (\mathbf{x}_t,t,\mathbf{c})
        -
        (\boldsymbol{\epsilon}-\mathbf{x}_0)
        \right\|_2^2
    \right].
    \label{eq:flow_matching_loss}
\end{equation}
Here, $\mathcal{L}_{\mathrm{FM}}$ is the flow matching loss, and $\boldsymbol{\theta}$ is the model parameter vector. $\mathbf{c}$ is the text condition vector, and $\mathbf{v}_{\boldsymbol{\theta}}$ is the conditional velocity field. $\|\cdot\|_2$  denotes the $\ell_2$ norm, and $\mathbb{E}$ denotes expectation.

During inference, the model starts from initial noise and iteratively denoises along the discrete schedule $\mathbb{T}_N=\{t_i\}_{i=0}^{N}$ to obtain the generated sample as follow:
\begin{equation}
    \mathbf{x}_0^{(N)}
    =
    G_{\boldsymbol{\theta}}
    (\boldsymbol{\epsilon},\mathbf{c};\mathbb{T}_N).
    \label{eq:rollout_generation}
\end{equation}
A rollout is the full trajectory used to generate one candidate. Each rollout step is one denoising transition between consecutive time boundaries. The superscript $N$ counts the denoising steps in a rollout. $\mathbb{T}_N$ is a discrete denoising schedule with $N+1$ time boundaries. $t_i$ is the discrete time point at index $i$, with 
$1=t_0>t_{1}>\cdots>t_N=0$. $G_{\boldsymbol{\theta}}$ is the generation mapping defined jointly by the model and sampling solver. $\mathbf{x}_0^{(N)}$ is the final latent representation after $N$ denoising steps. Denoising schedules and step counts determine sampling costs and affect the final output through numerical integration.


\noindent\textbf{\textit{Reinforcement Learning.}}
RL for generative models optimizes the generation policy by maximizing expected reward as:
\begin{equation}
    \max_{\boldsymbol{\theta}} J(\boldsymbol{\theta}), \space
    J(\boldsymbol{\theta})
    =
    \mathbb{E}_{\mathbf{c},\,\boldsymbol{\epsilon}}
    \left[
        r\!\left(\mathbf{x}_0^{(N)},\mathbf{c}\right)
    \right],
    \label{eq:rl_objective}
\end{equation}
where $J(\boldsymbol{\theta})$ is the model's expected reward objective, and $r(\cdot,\cdot)$ is a scalar reward function.


For RL based on relative rewards within a group, the model performs $M$ rollouts for the same text condition $\mathbf{c}$. Each rollout takes $N$ denoising steps and produces one candidate. We compute the reward of candidate $i$ as:
\begin{equation}
    r_i^{(N)}
    =
    r\left(
        D(G_{\boldsymbol{\theta}}
        (\boldsymbol{\epsilon}_i,\mathbf{c};\mathbb{T}_N)),
        \mathbf{c}
    \right).
    \label{eq:rollout_reward}
\end{equation}
Here, $D(\cdot)$ is the image decoder, and 
$M$ is the number of candidates per group. $i \in \{1,\ldots,M\}$ indexes samples within the group. $\boldsymbol{\epsilon}_i$ is the initial noise vector for candidate $i$, and $r_i^{(N)}$ is its scalar reward after $N$ rollout steps.



The corresponding advantages within each group are defined as:
\begin{equation}
    A_i^{(N)}
    =
    \frac{
        r_i^{(N)}-\mu_r^{(N)}
    }{
        \sigma_r^{(N)}+\delta
    }.
    \label{eq:group_advantage}
\end{equation}
Here, $A_i^{(N)}$ is the scalar advantage of candidate $i$. $\mu_r^{(N)}$ and $\sigma_r^{(N)}$ are the mean and standard deviation of group rewards across the $M$ candidates after $N$ denoising steps per rollout. $\delta>0$ is a constant for numerical stability.

Thus, for a given model, text condition, and set of initial noise vectors, the rollout schedule affects both absolute sample rewards and relative reward relationships within the group, as well as the advantage distribution. We denote the group advantage vector from $N$ rollout steps as:
\begin{equation}
    \boldsymbol{a}^{(N)}
    =
    \left[
        A_1^{(N)},\ldots,A_M^{(N)}
    \right].
    \label{eq:advantage_vector}
\end{equation}
Here, $\boldsymbol{a}^{(N)}\in\mathbb{R}^{M}$ is the vector of scalar advantages for all $M$ candidates in the group.

To compute the reference advantage vector $\boldsymbol{a}^{(\mathrm{ref})}$, we keep the model parameters, text condition, and initial noise vectors fixed. We regenerate the group using the standard inference schedule $\mathbb{T}_{\mathrm{ref}}$ and apply the same within-group reward normalization. Entry $i$ in both vectors corresponds to the same initial noise $\boldsymbol{\epsilon}_i$. Varying the denoising step count $N$ can change the advantage values, but both vectors always have $M$ entries.

Unlike conventional generation tasks, RL rollouts primarily provide effective optimization signals for policy updates. Reducing rollout compute therefore does not necessarily weaken optimization. Its impact also depends on the fidelity of rewards and advantages from fewer sampling steps. This observation motivates reformulating fixed step rollouts as adaptive compute allocation.

\subsection{Rollout as Adaptive Computation Allocation}
\label{adaroll}

\noindent\textbf{\textit{Problem Reformulation.}}
As discussed in Sec.~\ref{RL_GM}, the rollout budget determines online sampling costs and affects RL advantage signals through generated outputs. Yet compute needs vary with prompt complexity and training stage. We thus reformulate fixed step rollouts as dynamic compute allocation guided by learning outcomes. The aim is to preserve optimization information consistent with the reference advantage vector using minimal sampling compute. This objective can be expressed as:
\begin{equation}
    \min_{N\in\mathbb{B}} N,\quad
    \mathrm{s.t.}\quad
    \Delta(\boldsymbol{a}^{(N)},\boldsymbol{a}^{(\mathrm{ref})})
    \leq \tau,
    \label{eq:adaptive_rollout_objective}
\end{equation}
Here, $\mathbb{B}$ is the set of candidate values for the total number of denoising steps per rollout. $\Delta(\cdot,\cdot)$ measures the discrepancy between the two $M$-dimensional advantage vectors, and $\tau$ is the allowed deviation threshold for advantage signals.



Solving this problem directly would require an additional rollout under the standard inference schedule for each candidate in the group to compute $\boldsymbol{a}^{(\mathrm{ref})}$. To avoid this cost, we use a lightweight step predictor to estimate the remaining computation from information already available in the denoising prefix.

\noindent\textbf{\textit{Temporally Aligned Prefix Evolution.}}

We first follow the original sampling schedule for the prefix denoising steps. Let 
$B$ be the original total rollout steps and 
$P$ the prefix step count, with $0<P<B$. The original schedule $\mathbb{T}_B$ is given by:
\begin{equation}
    \mathbb{T}_B
    =
    (s_j)_{j=0}^{B},
    \quad
    1=s_0>s_1>\cdots>s_B=0.
    \label{eq:base_schedule}
\end{equation}
where the candidate budget set satisfies $\mathbb{B}\subseteq\{P+1,\ldots,B\}$, and $s_j$ is the time boundary at index $j$ in the original sampling schedule. The first $P$ denoising transitions along this schedule yield the intermediate latent state:
\begin{equation}
    \mathbf{x}_{s_P}
    =
    G_{\boldsymbol{\theta}}
    \left(
        \boldsymbol{\epsilon},
        \mathbf{c};
        \{s_j\}_{j=0}^{P}
    \right).
    \label{eq:prefix_evolution}
\end{equation}

We keep the prefix time boundaries identical to those in the original sampling schedule. This provides reliable state observations for predicting subsequent compute allocation.


\noindent\textbf{\textit{State-Aware Rollout Allocation.}}
The semantic complexity of a prompt alone cannot fully capture the difficulty of generating an image. Even for the same prompt, denoising trajectories can differ across noise initializations and training stages. We therefore jointly model the text condition, intermediate latent state, and preceding denoising dynamics. Specifically, we represent the generation state as:
\begin{equation}
    \mathbf{h}
    =
    F_{\mathrm{fuse}}
    \left(
        \mathbf{c},
        \mathbf{x}_{s_P},
        \mathbf{d}_P
    \right),
    \label{eq:state_representation}
\end{equation}
Here, $\mathbf{d}_P$ describes how the latent changes over the first $P$ denoising steps. $F_{\mathrm{fuse}}$ is the mapping that fuses features from multiple sources, and $\mathbf{h}$ is the fused generation state representation.

For the $M$ candidates sharing the same prompt, we further aggregate their state representations within the group:
\begin{equation}
    \bar{\mathbf{h}}
    =
    F_{\mathrm{agg}}
    \left(
        \{\mathbf{h}_i\}_{i=1}^{M}
    \right),
    \label{eq:group_state}
\end{equation}
Here, $\mathbf{h}_i$ is the generation state representation of candidate $i$. $F_{\mathrm{agg}}$ aggregates features within the group, and $\bar{\mathbf{h}}$ is the group level generation state representation.

Based on this state representation, we build a lightweight step prediction model and formulate subsequent compute allocation as discrete budget prediction:
\begin{equation}
    p_{\boldsymbol{\psi}}
    (\cdot \mid \bar{\mathbf{h}})
    =
    \operatorname{Softmax}
    \left(
        f_{\boldsymbol{\psi}}(\bar{\mathbf{h}})
    \right),
    \label{eq:budget_distribution}
\end{equation}
Here, $\boldsymbol{\psi}$ is the step prediction model's trainable parameter vector, and $f_{\boldsymbol{\psi}}$ outputs one logit for each candidate budget. The resulting distribution $p_{\boldsymbol{\psi}}(\cdot\mid\bar{\mathbf{h}})$ assigns a probability to each possible value $n\in\mathbb{B}$ of the rollout length $N$ defined in Sec.~\ref{RL_GM}. Each budget includes the $P$ prefix steps already taken. We select the most probable budget for the group:
\begin{equation}
    \hat{N}
    =
    \arg\max_{n\in\mathbb{B}}
    p_{\boldsymbol{\psi}}
    (n\mid\bar{\mathbf{h}}),
    \label{eq:budget_selection}
\end{equation}
The selected value $\hat{N}$ gives the total number of denoising steps for each rollout in the group. Each candidate therefore requires $\hat{N}-P$ further steps.


\noindent\textbf{\textit{Adaptive Schedule Reconstruction.}}
After selecting the adaptive rollout budget, we reconstruct the remaining denoising schedule. Rather than truncating the original trajectory, we repartition the remaining interval while keeping the prefix time boundaries unchanged. This lets generation reach the denoising endpoint with fewer model calls. The continuous reference indices of the tail schedule on the original schedule are defined as follows:

\begin{equation}
    u_j
    =
    P+(B-P)\frac{j}{\hat{N}-P},
    \label{eq:tail_index}
\end{equation}
Here, $j=0,\ldots,\hat{N}-P$，
$u_j$, and $u_j$ is the continuous index in the original schedule for the $j^{th}$ reconstructed tail time boundary.

Linear interpolation of the original time boundaries yields the reconstructed tail schedule as:

\begin{equation}
    \tilde{s}_j
    =
    (1-\lambda_j)s_{\lfloor u_j\rfloor}
    +
    \lambda_j s_{\lceil u_j\rceil},
    \label{eq:tail_interpolation}
\end{equation}
Here, $\lambda_j=u_j-\lfloor u_j\rfloor$. $\lfloor\cdot\rfloor$ and $\lceil\cdot\rceil$ denote the floor and ceiling operations, respectively. $\tilde{s}_j$ is the reconstructed time boundary. The prefix and reconstructed tail schedules together form the adaptive denoising schedule:

\begin{equation}
    \mathbb{T}_{\hat{N}}
    =
    \{s_j\}_{j=0}^{P}
    \cup
    \{\tilde{s}_j\}_{j=1}^{\hat{N}-P}.
    \label{eq:adaptive_schedule}
\end{equation}
This schedule preserves the original prefix and satisfies $\tilde{s}_0=s_P$ and $\tilde{s}_{\hat{N}-P}=0$. When $\hat{N}=B$, it exactly recovers the original sampling schedule.

Finally, the model completes the rollout along the adaptive schedule as:
\begin{equation}
    \mathbf{x}_0^{(\hat{N})}
    =
    G_{\boldsymbol{\theta}}
    \left(
        \boldsymbol{\epsilon},
        \mathbf{c};
        \mathbb{T}_{\hat{N}}
    \right).
    \label{eq:adaptive_generation}
\end{equation}
The generated outputs are then used to compute rewards and advantages. The model is updated using the original RL objective.


This design decouples rollout compute allocation from generation policy optimization. The adaptive sampling mechanism can thus integrate into different RL frameworks as a plug and play component.

\subsection{Performance-Driven Recursive Co-Evolution}
\label{Co-Evolution}

The model's capabilities and output distribution continually evolve during RL. We therefore propose recursive joint evolution driven by performance feedback. The model's learning outcomes guide optimization of the step prediction model. This bidirectional feedback enables the generation and compute allocation policies to evolve together.

\noindent\textbf{\textit{Rollout-Guided Generative Policy Optimization.}}
At stage $k$ of co-evolution, the step predictor with parameters $\boldsymbol{\psi}_k$ uses the allocation mechanism in Sec.~\ref{adaroll} to select the total rollout length for each candidate group based on its current generation state. The generative model samples along the reconstructed schedule and uses the outputs to compute the group advantage vector $\boldsymbol{a}^{(\hat{N})}$. With the original RL objective unchanged, the model update can be expressed in a unified form as follows:
\begin{equation}
    \boldsymbol{\theta}_{k+1}
    =
    \mathcal{U}_{\mathrm{RL}}
    \left(
        \boldsymbol{\theta}_k;
        \mathbb{D}_k^{\mathrm{ada}}
    \right),
    \label{eq:generative_policy_update}
\end{equation}
Here, $k$ indexes the joint evolution stage. $\boldsymbol{\theta}_k$ and $\boldsymbol{\theta}_{k+1}$ are the model parameters before and after the stage update. $\mathbb{D}_k^{\mathrm{ada}}$ is the training dataset collected through adaptive rollouts at this stage. $\mathcal{U}_{\mathrm{RL}}$ is the model update operation performed by the original RL algorithm at this stage. This design lets the step prediction model affect optimization signals through dynamic compute allocation, thereby influencing learning outcomes without changing the generation policy's optimization objective.

\noindent\textbf{\textit{Performance-Driven Budget Predictor Optimization.}}
The step prediction model aims to improve RL outcomes driven by adaptive rollouts, not merely sample quality with fewer steps. We therefore use the model's performance gains at each stage under a unified inference protocol as feedback to optimize compute allocation. Before and after each joint evolution stage update, we use the standard inference schedule $\mathbb{T}_{\mathrm{ref}}$ to evaluate the model on an independent evaluation set as follow:

\begin{equation}
    q_k
    =
    \mathbb{E}_{\mathbf{c},\boldsymbol{\epsilon}}
    \left[
        r\left(
            G_{\boldsymbol{\theta}_k}
            (\boldsymbol{\epsilon},\mathbf{c};
            \mathbb{T}_{\mathrm{ref}}),
            \mathbf{c}
        \right)
    \right],
    \label{eq:standard_policy_evaluation}
\end{equation}
Here, $q_k$ is the model's expected reward under the standard inference protocol at the start of stage $k$. This expectation is estimated on an independent evaluation set.

Accordingly, the model's performance gain at this stage is defined as: 
\begin{equation}
    R_k=q_{k+1}-q_k,
    \label{eq:performance_feedback}
\end{equation}
Here, $R_k$ is the performance feedback for joint evolution stage $k$. It measures the model's learning gains under the current compute allocation policy.

The model's learning speed varies across training stages. Directly using stagewise performance gains as feedback may therefore lead to unstable feedback scales. We introduce a moving baseline based on past performance gains to convert stagewise feedback into a normalized meta advantage signal as:
\begin{equation}
    A_k^{\mathrm{meta}}
    =
    \frac{R_k-b_{k-1}}{\kappa},
    \label{eq:meta_advantage}
\end{equation}
Here, $A_k^{\mathrm{meta}}$ is the meta advantage at stage $k$. $b_{k-1}$ is the moving baseline based on performance gains from earlier stages. $\kappa>0$ is the feedback scaling factor.

Using this meta advantage signal, we feed the model's learning outcomes back to the step prediction model. We update the compute allocation policy by optimizing the log probabilities of budget decisions made during this stage. The process is formulated as:
\begin{equation}
    \mathcal{L}_{\mathrm{alloc}}
    (\boldsymbol{\psi})
    =
    -\frac{A_k^{\mathrm{meta}}}{L_k}
    \sum_{\ell=1}^{L_k}
    \log p_{\boldsymbol{\psi}}
    \left(
        \hat{N}_{k,\ell}
        \mid
        \bar{\mathbf{h}}_{k,\ell}
    \right),
    \label{eq:allocation_policy_loss}
\end{equation}
Here, $\mathcal{L}_{\mathrm{alloc}}$ is the compute allocation policy loss. $L_k$ is the number of cached budget decisions at stage $k$, and $\ell$ indexes these decisions. $\bar{\mathbf{h}}_{k,\ell}$ and $\hat{N}_{k,\ell}$ are the group level generation state representation and selected rollout budget for decision $\ell$ at this stage. A positive meta advantage increases the log probabilities of the stage's budget decisions. A negative one decreases them. Thus, the model's actual learning outcomes drive optimization of the step prediction model.


To prevent abrupt changes in the compute allocation policy between consecutive joint evolution stages, we use Kullback–Leibler (KL) divergence to constrain the acceptance of candidate updates as follows:
\begin{equation}
    \mathbb{E}_{\ell}
    \left[
        \mathrm{KL}
        \left(
            p_{\boldsymbol{\psi}_k}
            (\cdot\mid\bar{\mathbf{h}}_{k,\ell})
            \,\|\,
            p_{\boldsymbol{\psi}'}
            (\cdot\mid\bar{\mathbf{h}}_{k,\ell})
        \right)
    \right]
    \leq \xi,
    \label{eq:allocation_policy_constraint}
\end{equation}
Here, $\mathrm{KL}(\cdot)$ computes the KL divergence. $\boldsymbol{\psi}'$ denotes the candidate parameters of the step prediction model after optimization. $\xi>0$ is the allowed threshold for changes in the policy distribution. $\mathbb{E}_{\ell}$ averages over generation states associated with cached budget decisions. Candidate updates satisfying this condition are accepted. Otherwise, the original compute allocation policy is retained.

\noindent\textbf{\textit{Recursive Co-Evolution.}}
These two optimization processes create bidirectional recursive feedback between the generative model and the step prediction model. The step prediction model influences RL training through adaptive compute allocation based on generation states. In turn, the generative model's learning outcomes under the standard inference protocol provide new feedback to optimize the step prediction model. The full recursive joint evolution process is expressed as follows:

\begin{equation}
    \begin{aligned}
        \boldsymbol{\theta}_{k+1}
        &=
        \mathcal{U}_{\mathrm{RL}}
        \left(
            \boldsymbol{\theta}_k;
            \mathbb{D}_k^{\mathrm{ada}}
            (\boldsymbol{\theta}_k,\boldsymbol{\psi}_k)
        \right),\\
        \boldsymbol{\psi}_{k+1}
        &=
        \mathcal{U}_{\mathrm{alloc}}
        \left(
            \boldsymbol{\psi}_k;
            A_k^{\mathrm{meta}}
            (\boldsymbol{\theta}_k,\boldsymbol{\theta}_{k+1}),
            \mathbb{H}_k
        \right).
    \end{aligned}
    \label{eq:recursive_coevolution}
\end{equation}
Here, $k$ indexes the recursive joint evolution stage. $\mathcal{U}_{\mathrm{RL}}$ is the model update operation of the original RL algorithm. $\mathbb{D}_k^{\mathrm{ada}}(\boldsymbol{\theta}_k,\boldsymbol{\psi}_k)$ is the adaptive rollout training dataset jointly determined by the current generative model and step prediction model. $\mathcal{U}_{\mathrm{alloc}}$  updates the step prediction model using performance feedback and policy change constraints. $A_k^{\mathrm{meta}}(\boldsymbol{\theta}_k,\boldsymbol{\theta}_{k+1})$ is the meta advantage computed from standard inference performance before and after the model update at stage $k$. $\mathbb{H}_k$ is the set of cached group level generation states and corresponding budget decisions at this stage.



As recursive joint evolution continues, the updated generative model provides new generation states and performance feedback to the step prediction model. The updated step prediction model then participates in the next stage of RL training. Rollout compute allocation thus becomes a learnable component rather than a fixed external setting. It continually adapts as the generative model's capabilities change.

\section{Experiments}
\label{sec:experiments}

Shortening rollouts saves computation per batch. If the resulting rewards give the policy less useful guidance, however, the extra updates needed to reach the same performance could erase those savings. We test whether \ourmethod{} reaches comparable performance under standard inference in less training time. We then examine how allocating denoising steps affects the relative rewards within a prompt group and the policy gradient they induce.

\begin{figure*}[t]
    \centering
    \includegraphics[width=\linewidth,trim=0 93 0 0,clip]{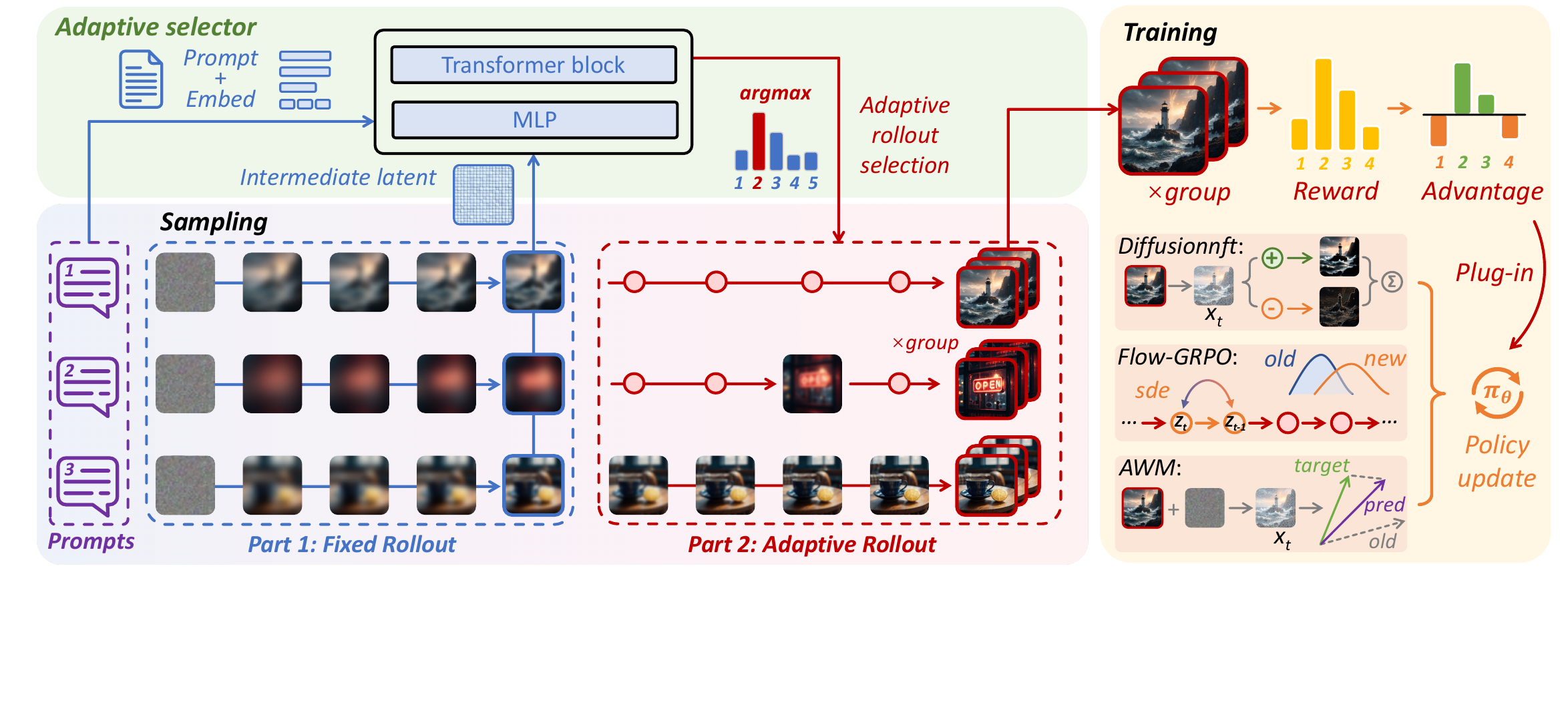}
    \caption{\textbf{Integrating \ourmethod{} into RL training.} Each prompt group follows the original schedule up to a shared decision point (blue). The allocator selects a budget for the group, and the sampler completes its trajectories on the corresponding schedule (red). The resulting samples and rewards feed into each algorithm's policy update.}
    \label{fig:framework}
\end{figure*}

\subsection{Experimental Setup}

\noindent\textbf{Plug-and-play integration.}
We integrate \ourmethod{} into Flow-GRPO-Fast, DiffusionNFT, and AWM~\cite{liu2026flow,zheng2026diffusionnft,xue2026awm}. As shown in Fig.~\ref{fig:framework}, the \Budget{} (ABA) observes the original denoising prefix and selects a common budget for candidates sharing a prompt. Each algorithm retains its learning objective and policy update rule. This lets us examine whether the same change to rollout benefits algorithms that use the resulting rewards differently.

\noindent\textbf{Training and evaluation protocols.}
For the main comparison, we train SD3.5-Medium with PickScore~\cite{kirstain2023pick} for 120 epochs. The original rollouts use 10 steps for Flow-GRPO-Fast and DiffusionNFT and 14 for AWM. We include shorter fixed schedules (\emph{Native}) to test whether uniformly reducing the step count suffices. For DiffusionNFT, two Native-8 variants use the same rollout but update the policy at seven and three time points, respectively.

We evaluate all policies in Table~\ref{tab:main_sd35_pickscore_ep120} with a common 40-step ODE solver, paired initial latents, and exponential moving average (EMA) weights. Fixing the inference schedule separates differences in the learned policies from differences in the samplers used to train them. We measure end-to-end training time for complete runs and count denoiser function evaluations (NFE) to compare rollout costs at a fixed checkpoint.

\begin{table*}[t]
\centering
\caption{Main comparison on SD3.5-Medium (PickScore-trained, aligned at 120 epochs) across ten evaluation metrics. \textit{Baseline (Official)} denotes the official full-step baseline, and \textit{Baseline (Expected)} denotes the uniform-step baseline matching the expected rollout step budget of Ours. All offline metrics are evaluated with 40-step ODE and paired initial latents using the rank-0 EMA weights. Within each RL framework, the best result per column is highlighted in \textbf{\underline{bold and underline}}, and \textbf{\#Top-1} counts the number of Top-1 wins across the 10 evaluation metrics.}
\label{tab:main_sd35_pickscore_ep120}
\setlength{\tabcolsep}{3.5pt}
\resizebox{\textwidth}{!}{%
\begin{tabular}{llccccccccccc|c}
\toprule
\textbf{Framework} & \textbf{Method} & \textbf{Time (Speedup)} & \textbf{PickScore} & \textbf{HPSv2.1} & \textbf{HPSv3} & \textbf{ImgRew} & \textbf{CLIP} & \textbf{Aesth.} & \textbf{SigLIP} & \textbf{UniRew} & \textbf{GenEval} & \textbf{OCR} & \textbf{\#Top-1} \\
\midrule
\multirow{3}{*}{Flow-GRPO}
 & Baseline (Official) & 6.62h (1.00$\times$) & 0.8496 & 0.3123 & 12.900 & 1.0005 & 0.2657 & 6.3589 & \textbf{\underline{0.1724}} & 3.1140 & 0.5822 & 0.3183 & 1/10 \\
 & Baseline (Expected) & 5.27h (1.26$\times$) & 0.8416 & 0.3062 & 12.346 & 0.9657 & 0.2659 & 6.3019 & 0.1706 & 3.0862 & 0.5821 & 0.3283 & 0/10 \\
 & \cellcolor{gray!12}\textbf{Ours} & \cellcolor{gray!12}\textbf{\underline{2.64h (2.51$\times$)}} & \cellcolor{gray!12}\textbf{\underline{0.8851}} & \cellcolor{gray!12}\textbf{\underline{0.3301}} & \cellcolor{gray!12}\textbf{\underline{13.964}} & \cellcolor{gray!12}\textbf{\underline{1.2326}} & \cellcolor{gray!12}\textbf{\underline{0.2680}} & \cellcolor{gray!12}\textbf{\underline{6.6437}} & \cellcolor{gray!12}0.1715 & \cellcolor{gray!12}\textbf{\underline{3.2500}} & \cellcolor{gray!12}\textbf{\underline{0.6211}} & \cellcolor{gray!12}\textbf{\underline{0.4310}} & \cellcolor{gray!12}\textbf{\underline{9/10}} \\
\midrule
\multirow{3}{*}{DiffusionNFT}
 & Baseline (Official) & 7.86h (1.00$\times$) & 0.8866 & 0.3291 & 13.850 & 1.2434 & 0.2690 & 6.4880 & 0.1758 & 3.2986 & \textbf{\underline{0.6713}} & \textbf{\underline{0.4938}} & 2/10 \\
 & Baseline (Expected) & 6.22h (1.26$\times$) & \textbf{\underline{0.8886}} & 0.3264 & 13.932 & 1.2493 & 0.2682 & 6.4846 & 0.1761 & 3.2874 & 0.6680 & 0.4885 & 1/10 \\
 & \cellcolor{gray!12}\textbf{Ours} & \cellcolor{gray!12}\textbf{\underline{3.45h (2.28$\times$)}} & \cellcolor{gray!12}0.8869 & \cellcolor{gray!12}\textbf{\underline{0.3352}} & \cellcolor{gray!12}\textbf{\underline{14.292}} & \cellcolor{gray!12}\textbf{\underline{1.3357}} & \cellcolor{gray!12}\textbf{\underline{0.2726}} & \cellcolor{gray!12}\textbf{\underline{6.5819}} & \cellcolor{gray!12}\textbf{\underline{0.1794}} & \cellcolor{gray!12}\textbf{\underline{3.3080}} & \cellcolor{gray!12}0.6494 & \cellcolor{gray!12}0.4632 & \cellcolor{gray!12}\textbf{\underline{7/10}} \\
\midrule
\multirow{3}{*}{AWM}
 & Baseline (Official) & 3.78h (1.00$\times$) & 0.8867 & 0.3250 & 13.985 & 1.2636 & \textbf{\underline{0.2729}} & \textbf{\underline{6.5875}} & \textbf{\underline{0.1795}} & 3.2907 & 0.6591 & 0.4527 & 3/10 \\
 & Baseline (Expected) & 3.44h (1.10$\times$) & 0.8887 & 0.3282 & 13.990 & 1.2618 & 0.2722 & 6.5818 & 0.1786 & 3.2936 & 0.6403 & \textbf{\underline{0.4820}} & 1/10 \\
 & \cellcolor{gray!12}\textbf{Ours} & \cellcolor{gray!12}\textbf{\underline{2.60h (1.45$\times$)}} & \cellcolor{gray!12}\textbf{\underline{0.8891}} & \cellcolor{gray!12}\textbf{\underline{0.3328}} & \cellcolor{gray!12}\textbf{\underline{14.261}} & \cellcolor{gray!12}\textbf{\underline{1.3044}} & \cellcolor{gray!12}0.2711 & \cellcolor{gray!12}6.5642 & \cellcolor{gray!12}0.1774 & \cellcolor{gray!12}\textbf{\underline{3.3080}} & \cellcolor{gray!12}\textbf{\underline{0.6667}} & \cellcolor{gray!12}0.3784 & \cellcolor{gray!12}\textbf{\underline{6/10}} \\
\bottomrule
\end{tabular}%
}
\end{table*}


\begin{figure*}[t]
    \centering
    \includegraphics[width=\textwidth]{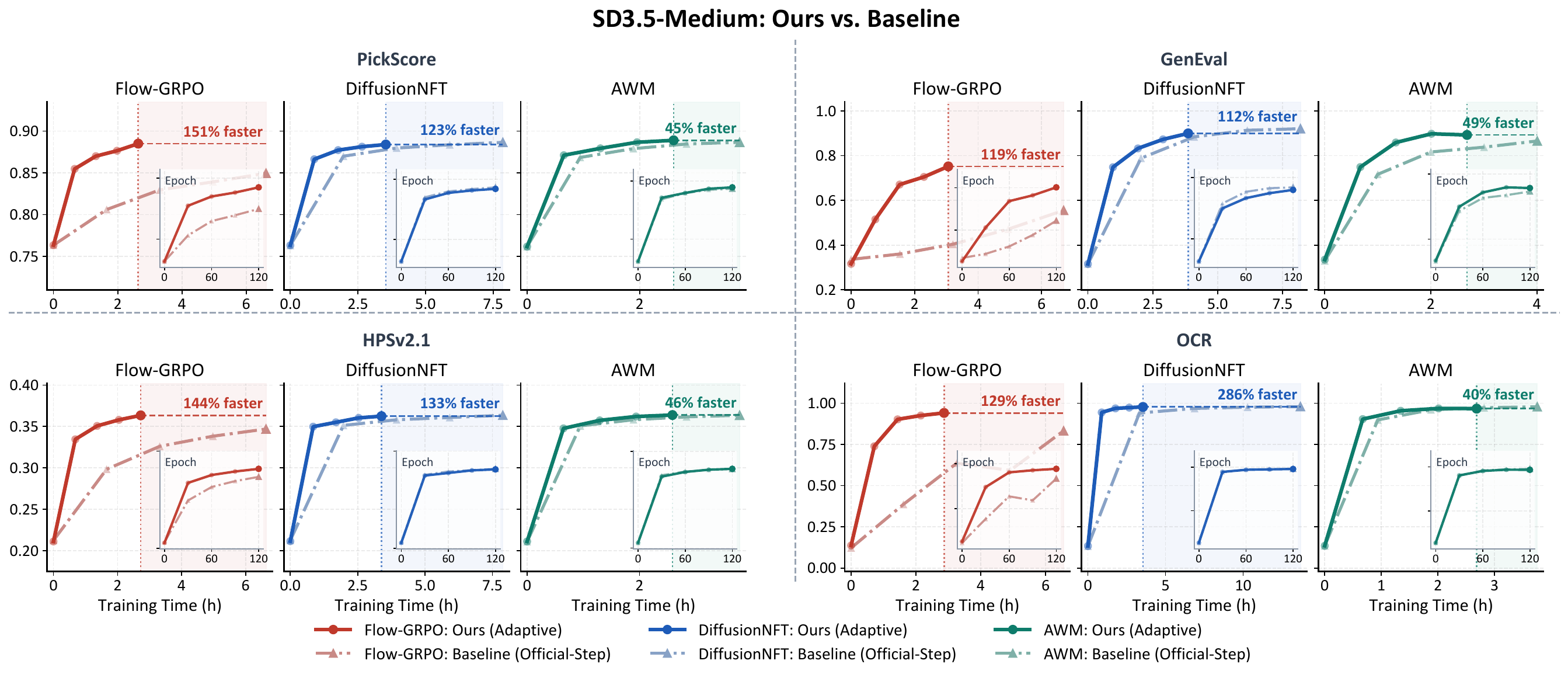}
    \caption{\textbf{SD3.5-Medium: Ours vs.\ Baseline across Three RL Frameworks and Four Rewards.} \textbf{Left:} Wall-clock efficiency (reward vs.\ active training time), where shaded regions highlight the training time saved by Ours relative to the Official-Step baseline. \textbf{Right:} Per-epoch convergence (reward vs.\ completed epochs) evaluated under the shared deterministic Evaluation Step reference.}
    \label{fig:main_sd35_baseline}
\end{figure*}

\begin{figure*}[t]
    \centering
    \includegraphics[width=\textwidth]{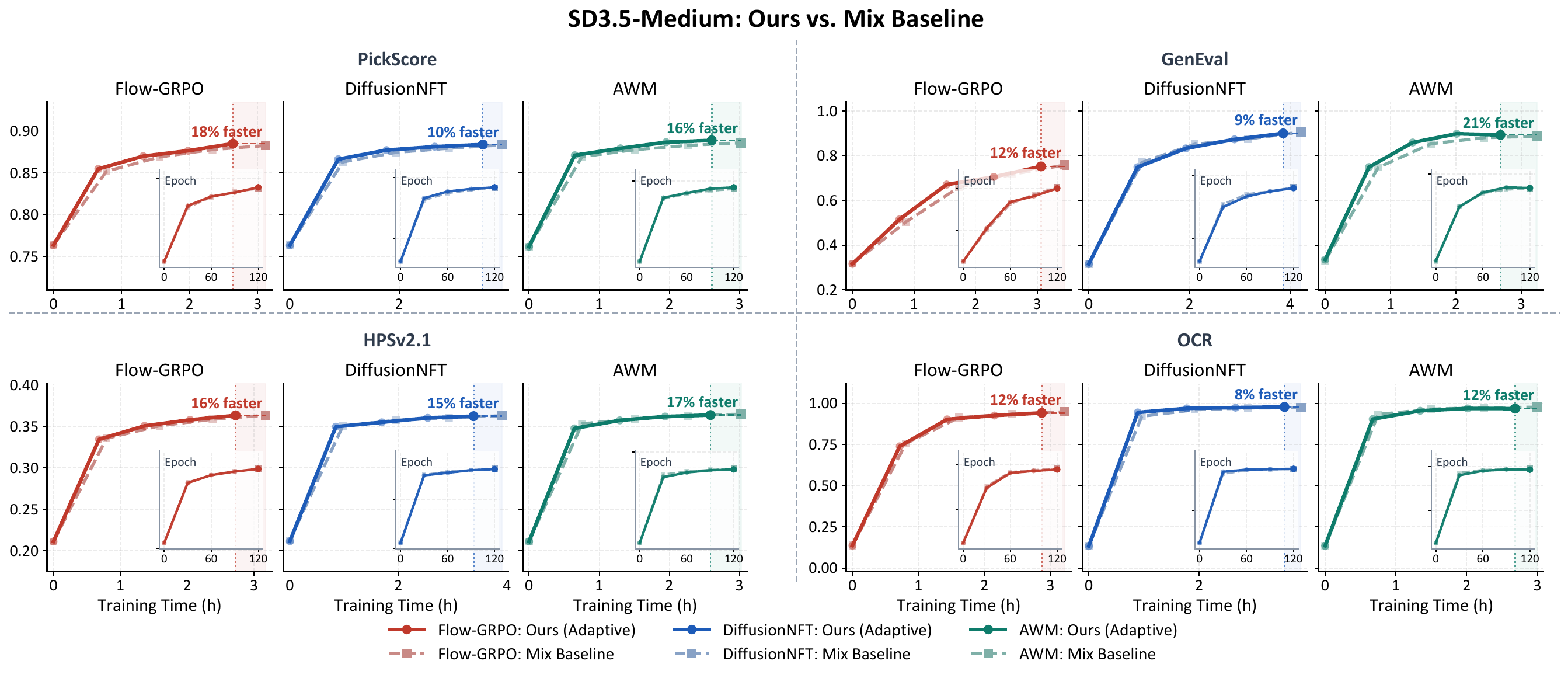}
    \caption{\textbf{SD3.5-Medium: Ours vs.\ Mix Baseline across Three RL Frameworks and Four Rewards.} \textbf{Left:} Wall-clock efficiency comparison showing additional compute savings from adaptive rollout allocation over the Mix Baseline. \textbf{Right:} Per-epoch convergence trajectories evaluated under the shared valuation Step reference.}
    \label{fig:main_sd35_mix}
\end{figure*}

\begin{figure}[t]
    \centering
    \includegraphics[width=\columnwidth]{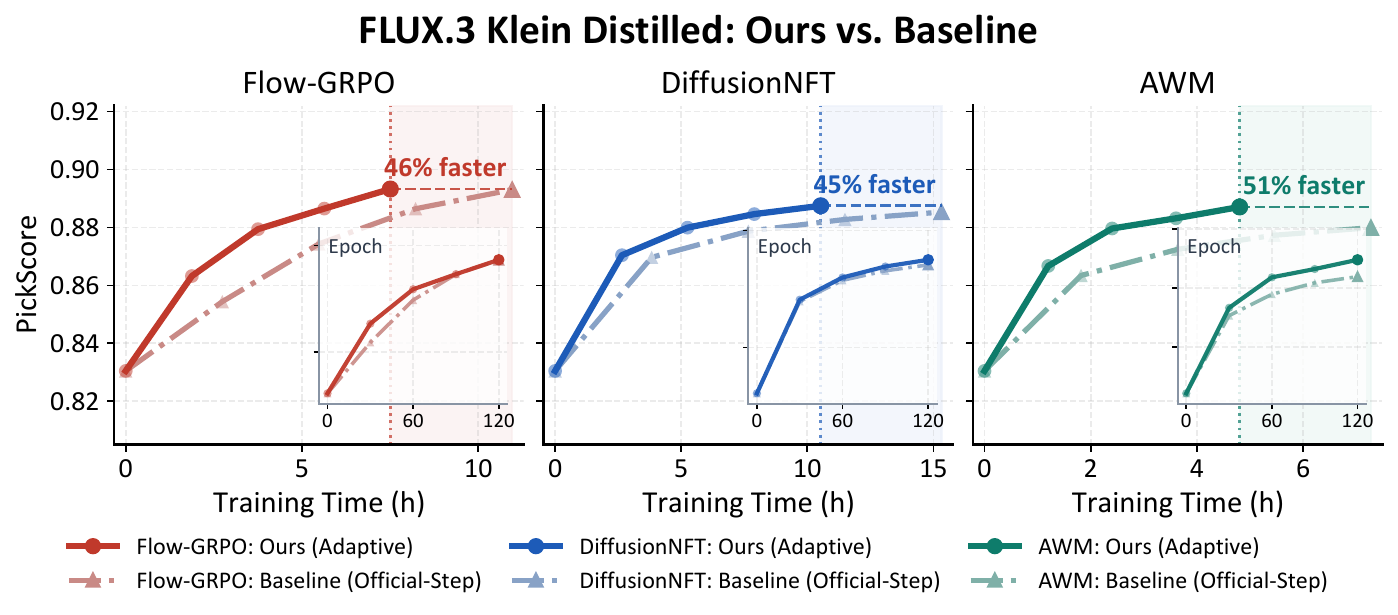}
    \caption{\textbf{FLUX.3 Klein Distilled: Ours vs.\ Baseline across Three RL Frameworks.} \textbf{Left:} Wall-clock PickScore trajectories highlighting consistent training-time savings. \textbf{Right:} Per-epoch PickScore convergence evaluated under the deterministic ODE reference.}
    \label{fig:main_flux3_baseline}
\end{figure}

\subsection{Training Efficiency and Policy Quality}

\noindent\textbf{Can shorter rollouts preserve policy quality?}
Across all three algorithms, \ourmethod{} finishes training earlier than the original schedule and achieves a comparable or slightly higher PickScore at evaluation (Table~\ref{tab:main_sd35_pickscore_ep120}). Uniformly shortening the native schedule gives mixed results. For Flow-GRPO-Fast, uniform shortening saves time at the expense of PickScore, whereas \ourmethod{} preserves PickScore in less time. For DiffusionNFT, the shorter native schedule already preserves PickScore when the policy trains on all available time points. Using fewer update points accounts for much of the additional speedup but lowers PickScore. \ourmethod{} recovers the original schedule's PickScore at roughly the cost of this faster variant.

\noindent\textbf{What transfers beyond the training reward?}
To examine what a comparable PickScore implies for other capabilities, we evaluate the same policies under additional metrics (Table~\ref{tab:main_sd35_pickscore_ep120}). Both HPSv2.1 and UniReward improve over the original schedule across algorithms. In contrast, OCR scores decline under every algorithm, most clearly for AWM. The evidence for a free lunch is strongest for the training objective and closely related preference metrics.

\noindent\textbf{Learning progress across rewards and backbones.}
For rollout savings to accelerate RL, they must preserve the policy's learning progress. We therefore compare performance against both elapsed time and completed epochs in Figure~\ref{fig:main_sd35_baseline}.
Across training rewards on SD3.5, \ourmethod{} reaches strong performance sooner, while the epoch curves show broadly preserved learning progress. Flow-GRPO also improves at the same epoch count, indicating that shorter rollouts can still provide effective optimization signals. We next examine whether adaptive allocation remains useful when the baseline already trains efficiently. In Figure~\ref{fig:main_sd35_mix}, the per-epoch trajectories largely overlap, but \ourmethod{} reaches comparable rewards in less time. This supports an additional benefit from adapting rollout computation within the faster training configurations. Finally, Figure~\ref{fig:main_flux3_baseline} tests whether this benefit extends to the advanced backbone, i.e., FLUX.3 Klein Distilled. The consistent benefit across these update rules supports the design of rollout allocation as a shared component that can improve training efficiency across RL frameworks.

\subsection{How Does Allocation Affect the Learning Signal?}

\noindent\textbf{Isolating the effect of the rollout schedule.}
An extra denoising step could improve every image in a group while leaving their relative rewards unchanged. For a policy update based on group advantages, the relevant question is how well a short rollout preserves which candidates to favor and by how much. We use a longer deterministic ODE rollout from the same policy as a reference. Pairwise agreement measures whether candidate rankings are preserved. The cosine similarity between $\boldsymbol{a}^{(N)}$ and $\boldsymbol{a}^{(\mathrm{ref})}$ (Sec.~\ref{RL_GM}) also detects changes in the relative weights of candidates whose ranks stay fixed.

We freeze policies trained with the native ten-step and eight-step schedules (\emph{Official-Step-Trained} and \emph{Expected-Step-Trained}, respectively). For each policy, we pair prompts and initial latents across \ourmethod{}, the fixed eight-step sampler (\emph{Expected-Step}), and the reference.

\begin{figure}[t]
    \centering
    \includegraphics[width=\columnwidth]{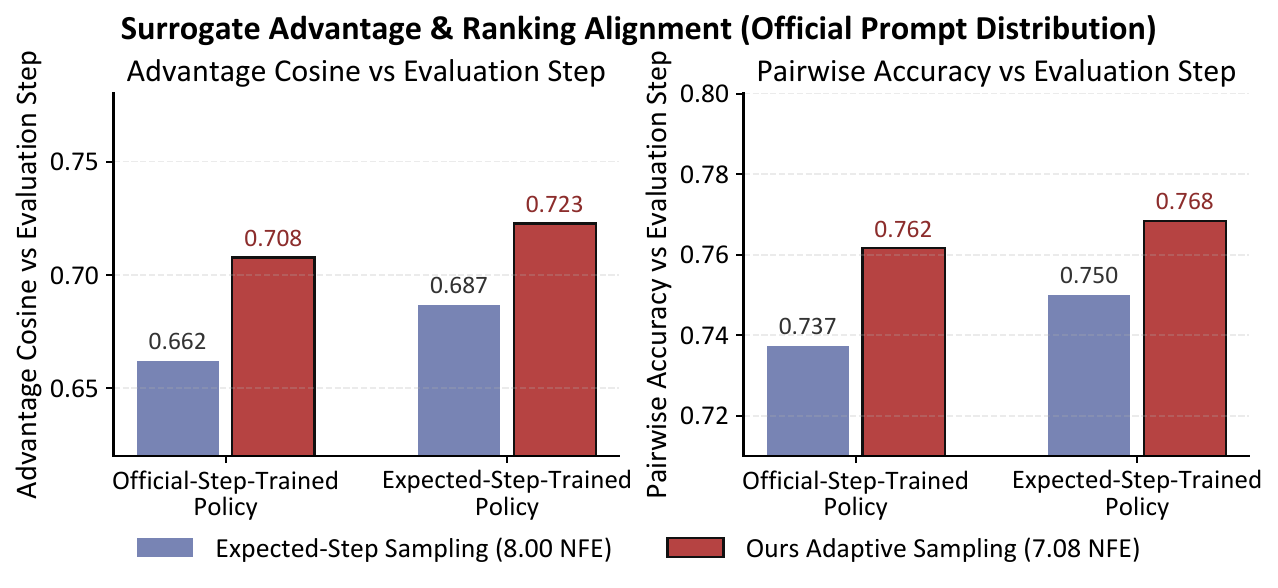}
    \caption{\textbf{Agreement with the reference on the empirical prompt distribution.} Each pair of bars compares samplers at the same policy weights. \ourmethod{} uses 7.08 NFE per image on average and improves both advantage cosine and pairwise agreement over the fixed eight-step schedule.}
    \label{fig:exp01_official}
\end{figure}

\noindent\textbf{Learning signals under a smaller average budget.}
On the original prompt distribution, \ourmethod{} uses fewer denoiser evaluations on average yet preserves both candidate ordering and relative advantage weights more closely than the fixed sampler (Fig.~\ref{fig:exp01_official}). Even the policy trained with the fixed schedule shows this pattern. The extra steps spent by the fixed sampler therefore do not, on average, yield a more faithful learning signal.
\begin{figure*}[t]
    \centering
    \includegraphics[width=0.49\textwidth]{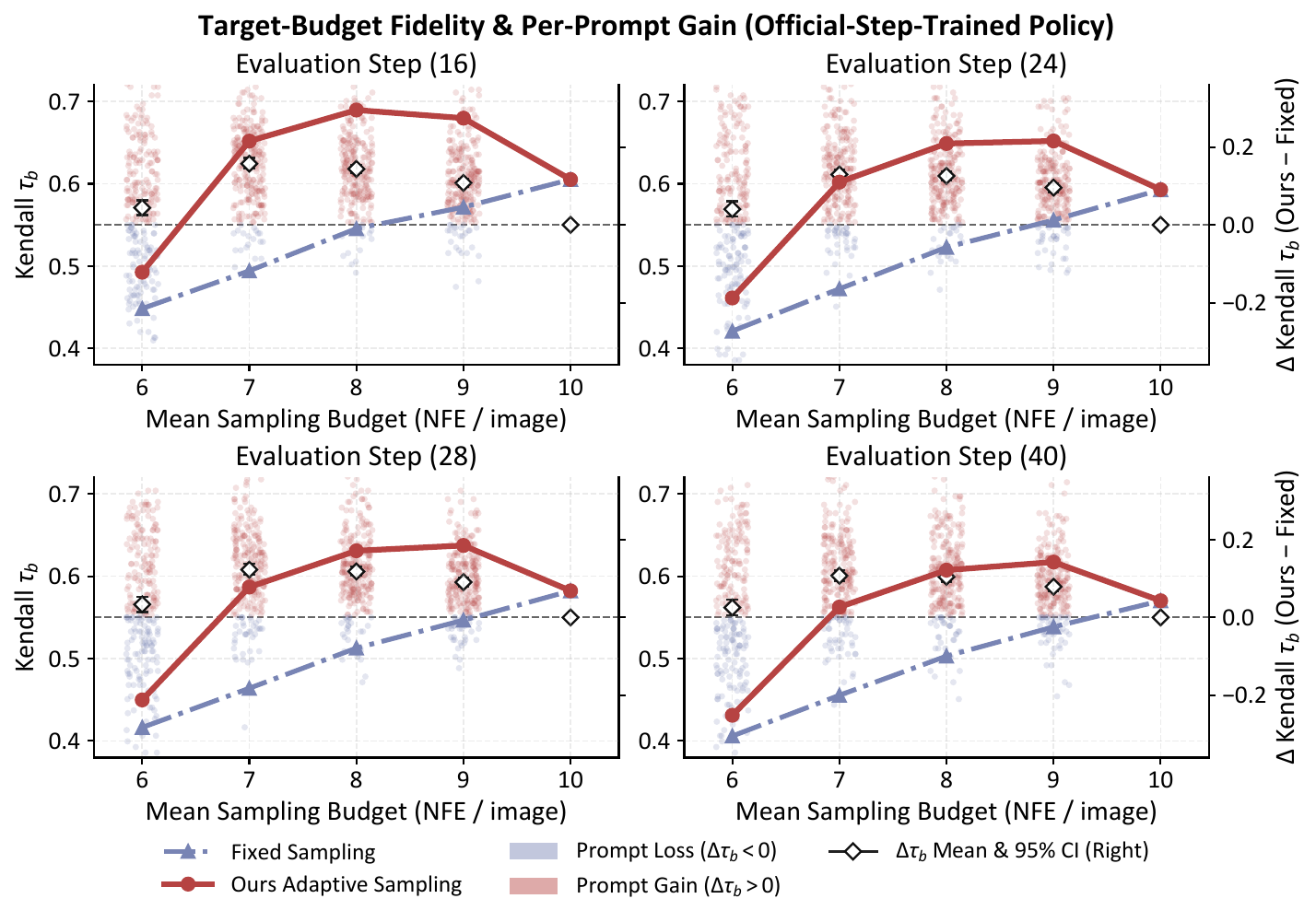}\hfill
    \includegraphics[width=0.49\textwidth]{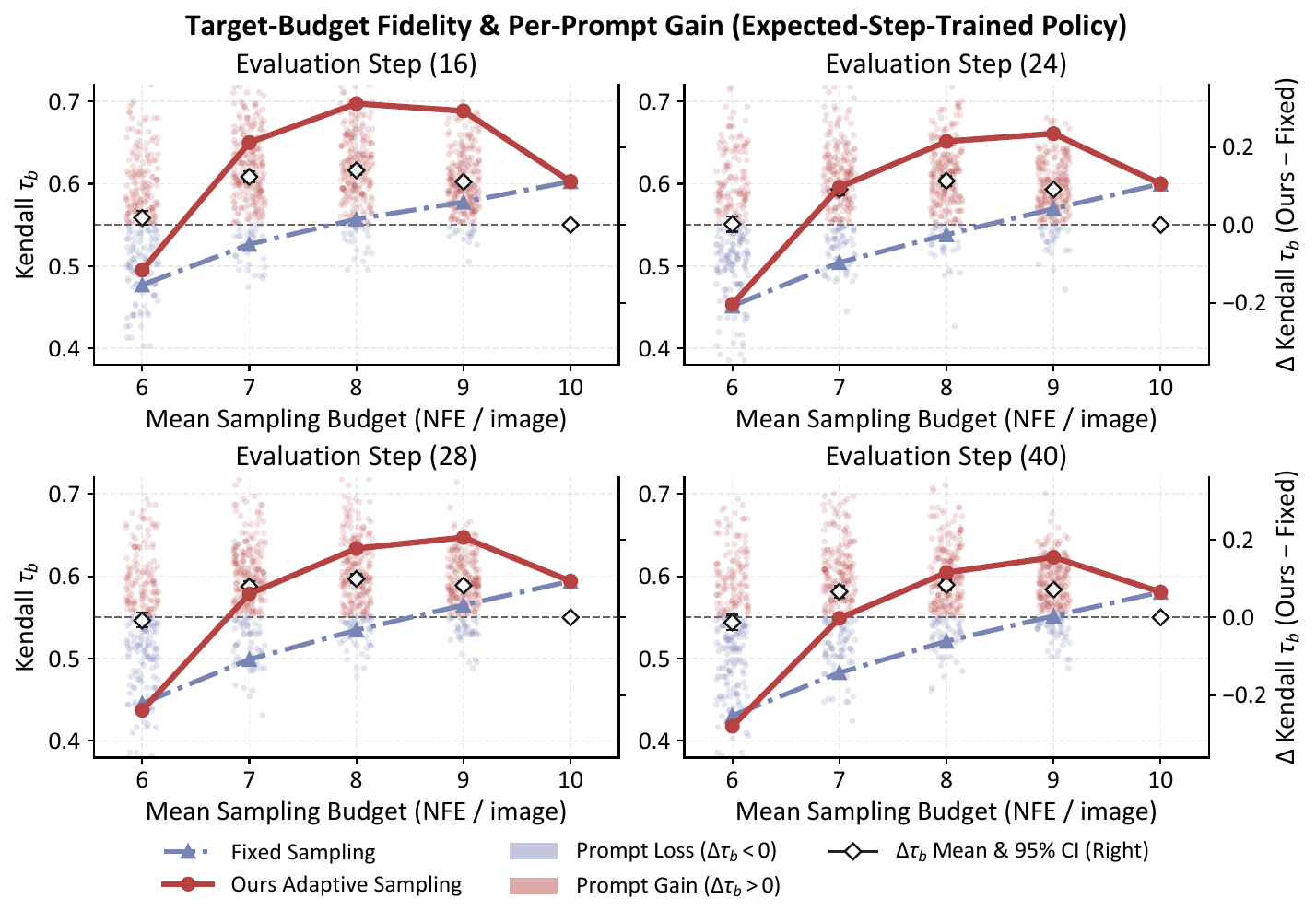}
    \caption{\textbf{Ranking agreement across rollout and reference budgets.} The left and right grids use policies trained with ten and eight steps, respectively. In each panel, curves show Kendall's $\tau_b$ against the indicated ODE reference. Points show paired changes for individual prompts, and diamonds give their means and 95\% confidence intervals.}
    \label{fig:exp05_budget_fidelity}
\end{figure*}
\begin{figure}[t]
    \centering
    \includegraphics[width=\columnwidth]{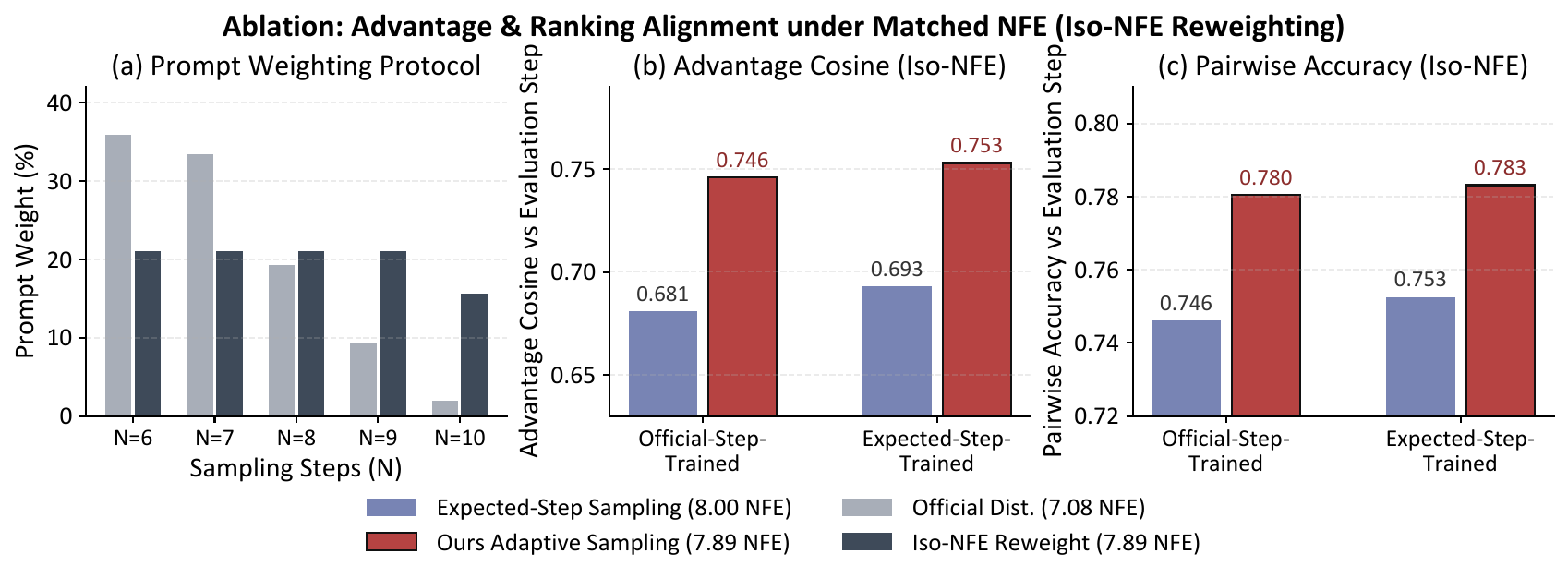}
    \caption{\textbf{Reweighting prompts to compare similar average budgets.} Panel (a) shows the weights assigned to groups receiving each budget. Giving more weight to longer rollouts raises the adaptive mean from 7.08 to 7.89 NFE, close to the fixed budget of 8. Panels (b) and (c) compare both samplers under these weights.}
    \label{fig:exp01b_iso_ablation}
\end{figure}

\noindent\textbf{Does the gain depend on the mix of prompts?}
ABA assigns short rollouts to most prompts in the corpus. These prompts consequently dominate the average in Fig.~\ref{fig:exp01_official}. We give more weight to groups assigned longer rollouts and apply the same weights to their paired fixed-budget samples. This brings the mean costs of the two samplers close together (Fig.~\ref{fig:exp01b_iso_ablation}). Both ranking and advantage alignment still favor \ourmethod{} on each policy. The prevalence of low-budget prompts alone cannot explain the gain.

\begin{figure}[t]
    \centering
    \includegraphics[width=\columnwidth]{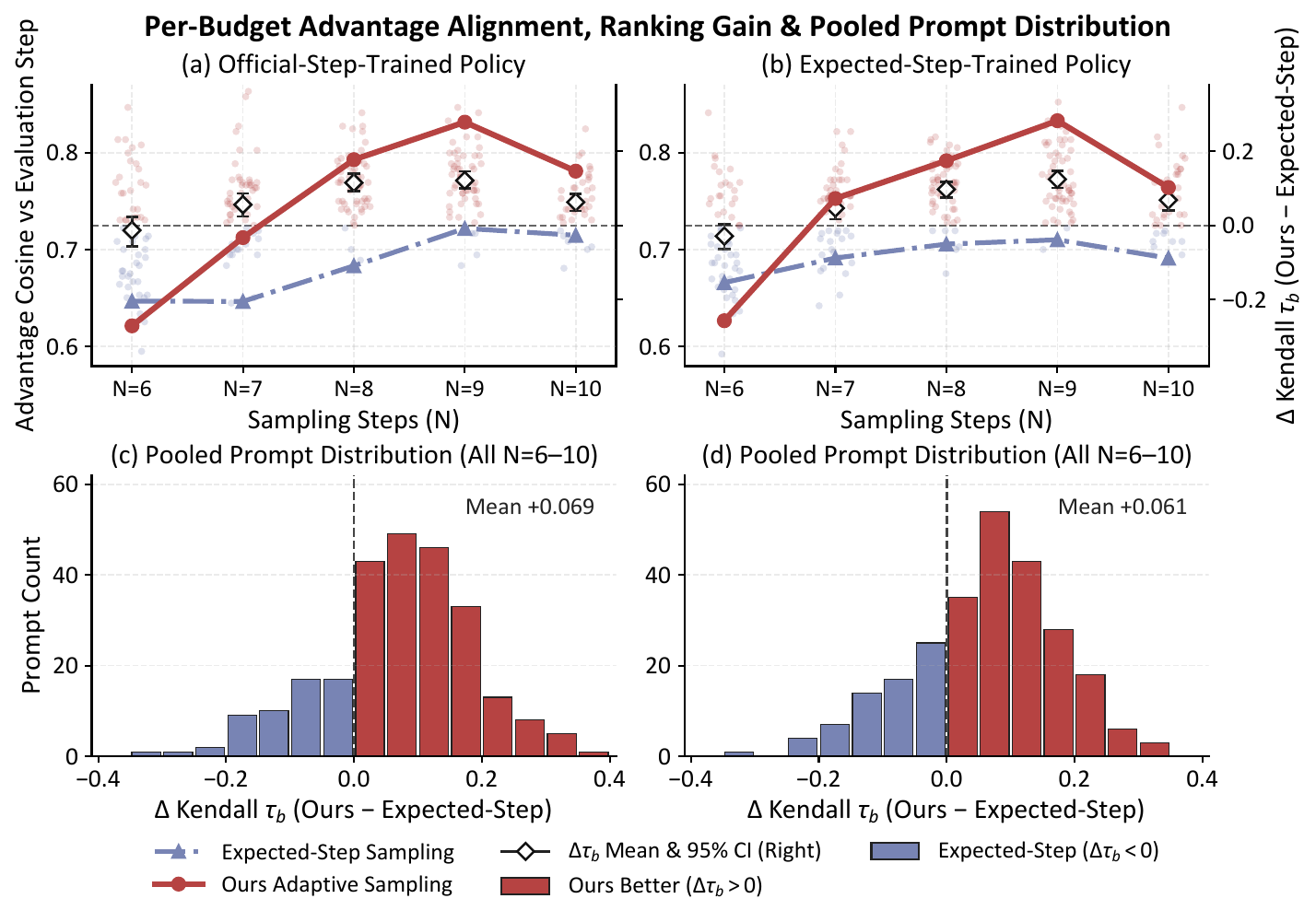}
    \caption{\textbf{Where does adaptive sampling help?} In (a) and (b), lines show advantage cosine (left axis). Dots show the change in Kendall's $\tau_b$ for individual prompts, and diamonds show means with 95\% confidence intervals (right axis). Panels (c) and (d) pool the changes across budgets for each policy.}
    \label{fig:exp03_combined_budget_ranking}
\end{figure}

\noindent\textbf{Step placement at a fixed rollout length.}
Similar average costs can conceal large differences in the budget spent on a given prompt. We group prompts by the budget $\hat N$ assigned by ABA and measure the change in Kendall's $\tau_b$ relative to fixed sampling, using the same reference ranking for both samplers (Fig.~\ref{fig:exp03_combined_budget_ranking}). The most informative group receives exactly the fixed sampler's budget. Here, \ourmethod{} retains the original prefix and redistributes the remaining steps over the tail. Both rankings and advantages agree more closely with the reference, showing that where the sampler places its steps matters even when their count is unchanged.

The shortest rollouts reveal the cost of further compression. In this group, the mean ranking gain is close to zero and advantage alignment weakens slightly. Gains in the other groups outweigh this loss on average, although some individual prompts still lose ranking fidelity. This variation helps explain why shortening every rollout by the same amount can sacrifice useful reward information.

\begin{figure}[t]
    \centering
    \includegraphics[width=\columnwidth]{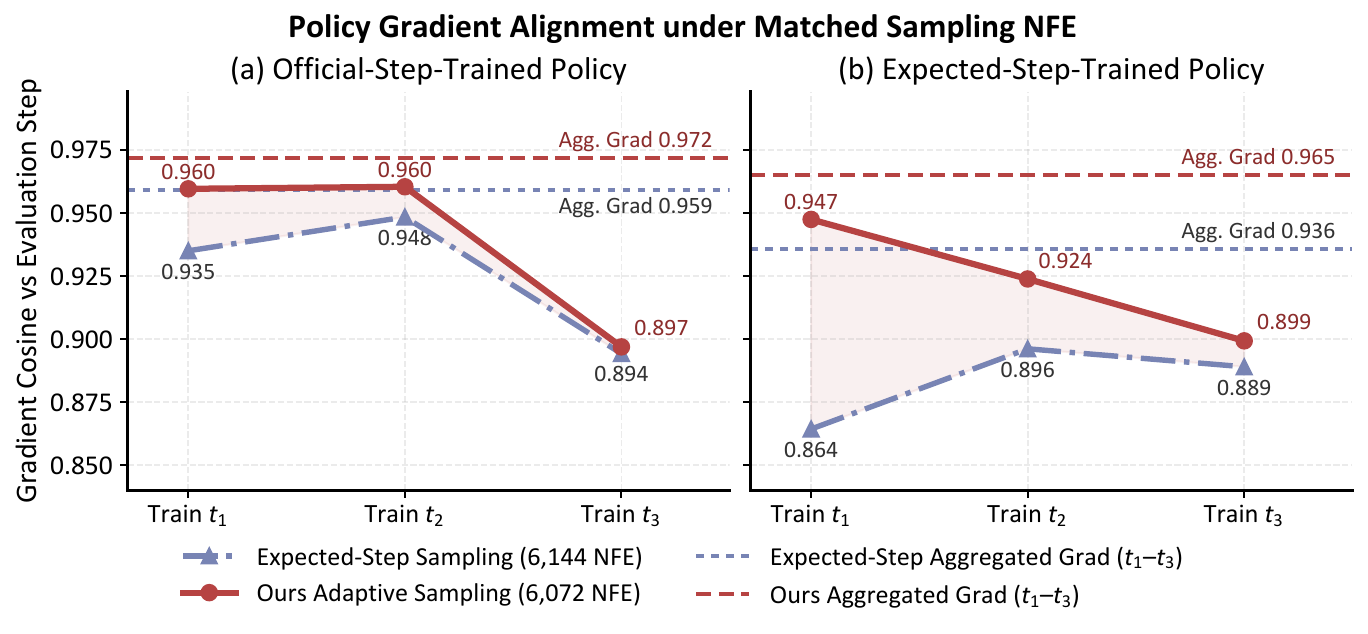}
    \caption{\textbf{Policy gradient alignment.} Markers show the cosine similarity to the reference gradient at each of three early training time points. Horizontal lines compare the gradients after summing over the three points. The samplers use 6,072 NFE (\ourmethod{}) and 6,144 NFE (fixed) in total.}
    \label{fig:exp04_gradient}
\end{figure}
\begin{figure}[t]
    \centering
    \includegraphics[width=\columnwidth]{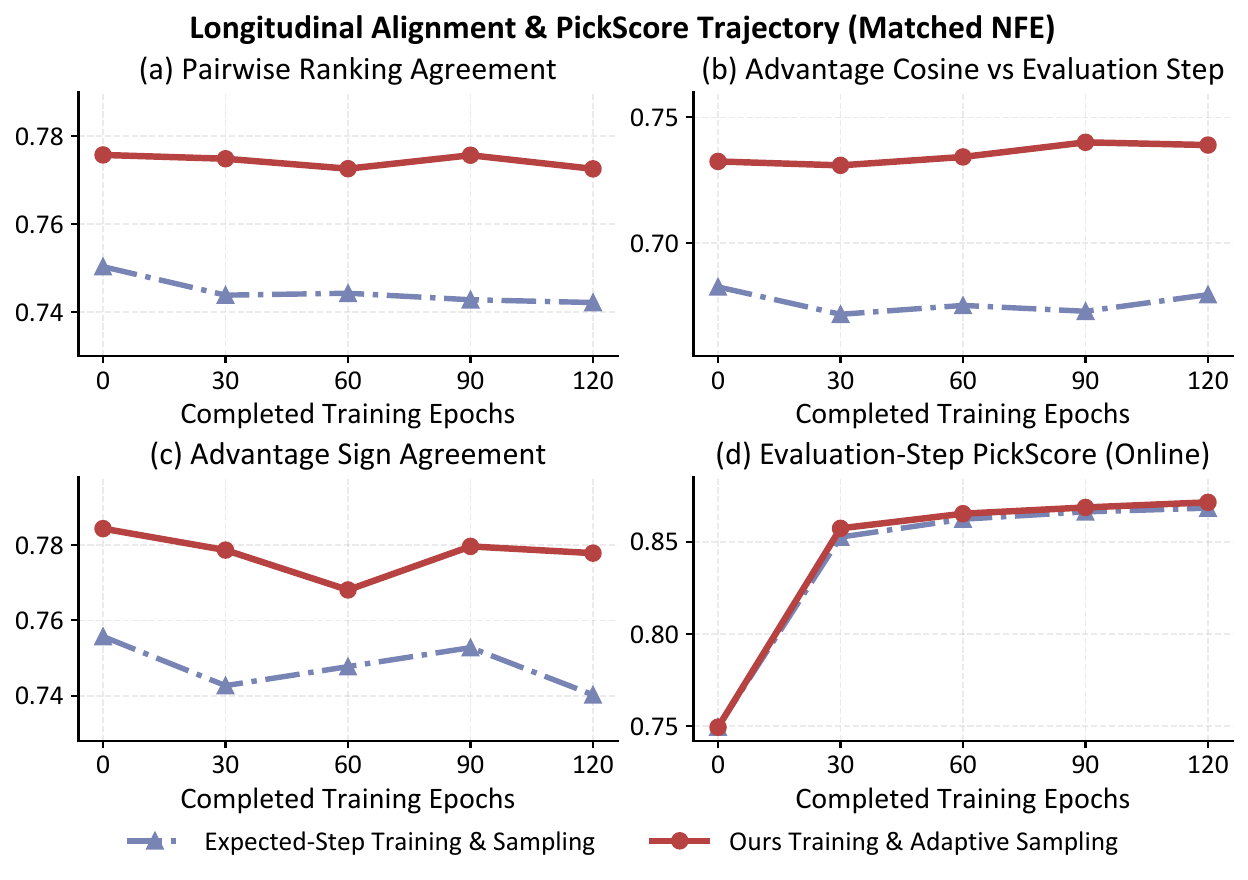}
    \caption{\textbf{Learning signals over 120 epochs.} Panels (a)--(c) compare each run's rollouts with a longer ODE rollout from the same checkpoint. Panel (d) evaluates both policies with the same inference schedule. The two runs start from identical adapter weights.}
    \label{fig:exp02_longitudinal}
\end{figure}
\noindent\textbf{When does allocation matter most?}
We next vary the mean budget available across prompts and compare adaptive and fixed sampling at each budget (Fig.~\ref{fig:exp05_budget_fidelity}). The ranking advantage peaks at intermediate budgets, where ABA can shorten some rollouts and retain more steps for others. Near the minimum budget, little room remains to redistribute steps. At the maximum, both schedules recover the original grid and the gap disappears. The same pattern holds across reference lengths, including a length held out during calibration.

\subsection{From Group Advantages to Policy Updates}

\noindent\textbf{Alignment of the policy gradient.}
Candidates contribute different gradients to a policy update. A small error in the advantage of an influential candidate can therefore matter more than several changes in rank. To test the effect on the update, we hold the policy, prompt batch, latent states, and training time points fixed. We vary only the advantages in the policy loss and compute gradients with respect to the adapter parameters without taking an optimizer step.

For both policies, the gradients obtained with \ourmethod{} align more closely with the reference gradient at each time point (Fig.~\ref{fig:exp04_gradient}). For the policy trained with the shorter schedule, the difference is clearest at the earliest, highest-noise time point. On both policies, the gain survives summation across time points. Adaptive sampling thus better preserves the direction of the combined gradient that drives the policy update.

\noindent\textbf{Do the gains persist as the policy evolves?}
As the policy improves, the same prompt can elicit different candidates, and the budget needed to distinguish them may change. This motivates updating ABA with feedback from the evolving policy. We train two policies from the same initialization with the same set of training time points. One run uses the fixed sampler throughout. In the other, \ourmethod{} updates ABA using changes in performance under standard inference. At regular checkpoints, we compare each sampler with a longer rollout from its own current policy under the reweighting protocol in Fig.~\ref{fig:exp01b_iso_ablation}.

The policies start with identical evaluation scores, yet \ourmethod{} already agrees more closely with the reference on candidate rankings and relative advantage weights (Fig.~\ref{fig:exp02_longitudinal}). This advantage persists at every checkpoint. Candidates also more often stay on the same side of the group mean reward, so the short and long rollouts agree more often on which candidates to favor. A modest PickScore lead emerges early and persists through the final checkpoint. Together with the time savings in Table~\ref{tab:main_sd35_pickscore_ep120}, these results show how shorter rollouts can support effective learning throughout training.

\section{Conclusion}
This work revisits prevailing rollout paradigms in generative model RL, showing that more denoising computation and higher sampled-image quality do not necessarily yield more effective learning signals. Based on this insight, we propose \ourmethod, which reformulates fixed-step rollouts as a learning-oriented dynamic computation allocation problem and employs performance feedback under a standard inference protocol to drive the recursive co-evolution of the generative model and compute allocation strategy. As a component shared across RL methods, \ourmethod can be seamlessly integrated into existing RL frameworks without modifying their learning objectives or policy update rules. Experiments demonstrate that \ourmethod reduces computational costs while improving generation performance. This work reveals an underexplored optimization opportunity in generative model RL and offers a new perspective on efficient training.

\clearpage
\bibliography{example_paper}
\bibliographystyle{icml2027}

\clearpage

\section{Related Works}

\subsection{Reinforcement Learning for Generative Models}

In recent years, computer vision and large-model technologies have advanced rapidly~\cite{zhao2026du3d,zhao2026sam2scene,liang2024keyvideollm,cao2026multivariate,liu2024synthvlm,liang2024evqascore,zhong2026vista,wang2026rare,yu2026ragocr,zhong2026raredash,an2024mc,cheng2026sanity,ma2026can,li2026videococo,ling2026gentrack,shen2025generative,cheng2026infodense,an2026unictokens,lu2026chordedit}. Generative models, particularly diffusion models~\cite{croitoru2023diffusion,zou2026mixture,jain2026diffusion,lukoianov2026locality,cao2026univvt} and flow matching models, have made significant progress in visual generation. To further improve their generative capabilities, reinforcement learning has increasingly become an important optimization approach~\cite{yan2025entropy,kirstain2023pick,ma2025hpsv3,clark2024directly}. DDPO~\cite{black2024training} and DPOK~\cite{fan2023dpok} formulate the iterative denoising process of diffusion models as a sequential decision-making problem and employ policy gradients to align the generative distribution with reward objectives. Subsequently, Flow-GRPO~\cite{liu2026flow} converts deterministic ODEs into stochastic SDEs, extending online reinforcement learning to flow matching models. Although these studies improve generative policy optimization from different perspectives, this work focuses on the upstream data construction process underlying learning signals. Specifically, we investigate how rollout computation allocation affects the actual learning performance of generative models and formulate it as a continuously optimizable decision-making process.

\subsection{Learning Signal Construction in Generative Models}

The effectiveness of learning signals directly affects the optimization performance of generative models. Existing studies on learning signal construction have mainly explored three aspects: reward modeling, reward design, and supervision signal selection. For reward modeling, methods such as ImageReward~\cite{xu2023imagereward}, PickScore~\cite{kirstain2023pick}, and HPSv3~\cite{ma2025hpsv3} learn from human preferences to construct generative quality assessment models, providing external rewards for policy optimization. For reward design, intrinsic rewards~\cite{yan2026past} and stage-aware reward assignment mechanisms~\cite{yan2026explore} have been introduced into the generation process to improve learning signal effectiveness. For supervision signal selection, online policy distillation provides finer-grained guidance for generative models through dense teacher supervision and adaptive supervision mechanisms~\cite{yan2026timing}. These studies primarily focus on the evaluation, construction, and allocation of learning signals. However, an important question remains: how should the Rollout computation used to construct learning signals itself be optimized? We approach this question from the perspective of sampling computation allocation, recognizing that the absolute generation quality of Rollout samples is not necessarily positively correlated with learning signal effectiveness. Accordingly, we use the actual learning performance of generative models, rather than sampling quality, as the optimization criterion for Rollout computation allocation.

\subsection{Rollout in Generative Model Reinforcement Learning}

Rollout is a fundamental component of online reinforcement learning for generative models, providing training samples and rewards for policy optimization~\cite{uehara2024understanding,lamba2025alignment,uehara2025inference,liu2026alignment}. Specifically, generative models start from initial noise and generate candidate samples through iterative denoising, which are subsequently evaluated by reward models. The resulting samples and rewards are then used to construct learning signals. Although different RL methods adopt different learning objectives and policy update rules, their training processes all rely on this fundamental component. Existing methods typically treat the number of Rollout sampling steps as a predefined training hyperparameter, whereas we formulate its computation allocation as an independently optimizable process, decoupled from the original policy update rules.



\end{CJK*}
\end{document}